\documentclass[letterpaper,journal]{IEEEtran}
\usepackage{amsmath,amssymb,graphicx,booktabs,cite,url}
\newcommand{\vct}[1]{\boldsymbol{#1}}

\newcommand{\clip}{\operatorname{clip}}

\usepackage{hyperref}
\hypersetup{hidelinks,
 pdftitle={Physics-Based Actuator Digital Twins for Predicting Joint Motion and Drive Current Across Payloads},
 pdfauthor={Qingyun Chen},
 pdfsubject={Robotics preprint},
 pdfkeywords={Actuator digital twins, strain-wave gearing, robot dynamics, dual encoders, drive current, payload}
}
\begin{document}
\title{Physics-Based Actuator Digital Twins for Predicting\\Joint Motion and Drive Current Across Payloads}
\author{Qingyun Chen\\[3pt]
{\normalsize ZeroErr Control Co., Ltd., Shenzhen, China}\\[1pt]
{\small \href{mailto:chenqingyun@zeroerr.com}{\texttt{chenqingyun@zeroerr.com}}\qquad
\href{https://orcid.org/0009-0004-6379-1732}{ORCID 0009-0004-6379-1732}}}
\maketitle
\thispagestyle{plain}
\pagestyle{plain}

\begin{abstract}
Changing a robot's payload alters both the motion of its joints and the current drawn by its drives, even when the position commands remain identical. We present a physics-based actuator digital twin that predicts both responses from integer position commands. Each actuator model closes the sampled servo loops through motor electrical dynamics, a compliant strain-wave transmission, and dual encoders. Six such models interact through a flexible multibody model of the arm. We use the internal position reference of each drive to register its recordings in time, leaving both encoder signals and current available for evaluation. On three held-out maneuvers, the pooled root-mean-square prediction errors were 5.36 output counts (64.3~$\mu$rad) and 0.382~A. Position prediction error was 66.6\% lower than that of an independent finite impulse response predictor fitted to each joint. We then executed the same six-axis reversal sequence three times with a bare wrist and three times with a 4.236-kg end assembly. We updated only the terminal link's mass properties and generated predictions before each loaded run. Against the same three loaded recordings, including the assembly reduced position prediction error from 13.61 to 6.77 counts and current prediction error from 1.464 to 0.471~A. The improvement held for both signals on five of the six joints in every loaded run.
\end{abstract}


\section{Introduction}
\IEEEPARstart{W}{hen} a manipulator picks up a part, the same joint position commands can produce different tracking errors and drive currents. The new load changes the gravity torque and inertia seen by several joints. Each controller responds to its local tracking error, and each motor torque changes the motion of the other joints through the arm. For an engineer selecting a process load, a practical question follows. Can the motion and current of every drive be predicted by changing only the mass properties of the end effector?

A digital twin ties a model to a particular physical system \cite{tao}. For this problem, an actuator is a natural unit of the model. It receives an integer position command and generates torque through a sampled controller, a motor, and a transmission. The drive records an internal position reference, two encoder readings, and a current signal. These channels distinguish the generation of the reference from the physical response to it. They also give a way to test the assembled model on the same signals that close its feedback loops.

Elastic-joint dynamics explain how transmission compliance separates motor and link motion \cite{spong}. Experiments on strain-wave drives have established the roles of nonlinear stiffness, hysteresis, friction, and periodic kinematic error \cite{tuttle,kirc,ghor,ruderman}. Identification methods for flexible industrial arms estimate parameters from motor motion or from combined dynamic measurements \cite{ni,madsen}. Secondary encoders also change the closed-loop dynamics when position and velocity feedback originate on opposite sides of the transmission \cite{mesmer}.

Yang \emph{et al.} \cite{joint} modeled a collaborative robot joint with a harmonic drive. Multidomain digital twins have also integrated multiple levels of industrial robot dynamics \cite{yang}. Torres Rodr\'iguez \emph{et al.} \cite{torres} validated an actuator twin on a physical pendulum and extended it to a simulated multi-axis mechanism. Our experiment tests a specific consequence of assembling actuator twins. A mechanical change at the wrist must propagate through the coupled arm and the individual servo loops to predict how the electrical and mechanical responses change on a physical six-axis robot.

We make three contributions. First, we connect the electrical and transmission states of each actuator to a common model of rotor, joint, flange, and link motion. This preserves the two sides of each transmission in the feedback path. Second, we register each drive's recording using its internal reference alone. We can then change one transmission term at a time and compare predictions at the same physical sample times. Third, we test payload transfer by predicting three loaded runs before execution and comparing each with an offline replay that omits the end assembly. A separate comparison measures how well the model predicts the change in the response itself.

\begin{figure*}[!t]
\centering
\includegraphics[width=\textwidth]{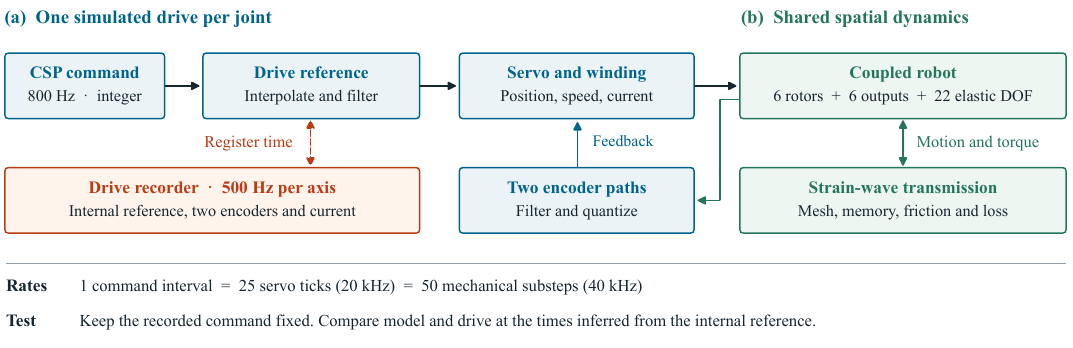}
\caption{Signals and update rates in the assembled twin. Each drive closes position feedback at the output and speed feedback at the motor. The recorded reference supplies the clock correspondence. The remaining recorder channels enter only the comparison.}
\label{fig:interface}
\end{figure*}

\section{The Joint Module as a Sampled System}
\label{sec:model}
\subsection{Command, reference, and sensor coordinates}
The simulated assembly has the same interface as a cyclic synchronous position (CSP) drive. A vector $\vct c_k\in\mathbb Z^6$ specifies six output positions at command index $k$. Each drive consumes one target every 1.25~ms. Interpolation and the configured position filter produce the internal reference $r_n$ at the servo period $h=50\,\mu$s. Thus, each command interval contains 25 servo updates. The calculation applies the drive zero and direction before integer interpolation, then converts to local angles for dynamics. This order matters when an increment spans only a few counts.

Fig.~\ref{fig:interface} shows the unit of composition. For one axis, let $\theta$ denote the rotor angle relative to the housing, $q$ the output angle, and $N>0$ the reduction ratio, all in consistent local directions. The measured angles in the model are
\begin{equation}
 y^m_n=\mathcal Q_m\{F_m[\theta]_n\},\qquad
 y^q_n=\mathcal Q_q\{F_q[q]_n\}.
 \label{eq:sensors}
\end{equation}
The operators $F_m$ and $F_q$ model the two encoder filters. The quantizers $\mathcal Q_m$ and $\mathcal Q_q$ use the native resolutions. The position loop uses the filtered output angle. The speed loop uses a filtered difference of motor readings. These signals therefore respond differently to both shaft twist and sensor dynamics.

\subsection{Servo loops and motor electrical dynamics}
Define $D_hx_n=(x_n-x_{n-1})/h$ and let $F_v$, $F_f$, and $F_i$ denote the configured speed-feedback, reference-feedforward, and current-command filters. For the position-only commands in this experiment, the drive computes
\begin{align}
 e^v_n &= N\{K_p(r_n-y^q_n)+k_f F_f[D_hr]_n\}\nonumber\\
       &\quad-F_v[D_hy^m]_n,\nonumber\\
 s_n &= \clip(s_{n-1}+g_v e^v_n,-s_{\max},s_{\max}),\nonumber\\
 i^d_n &= F_i[K_v e^v+s]_n+i^{\rm ff}_n.
 \label{eq:servo}
\end{align}
Here $K_p$ and $K_v$ are the converted position and speed gains, $k_f$ scales speed feedforward, $g_v$ is the integral increment per update, and $s_n$ is the integral contribution in amperes. The current feedforward gains are zero for these tests, so $i^{\rm ff}_n=0$. Define $\mathcal L_a(v)=\clip(v,-a,a)$. The current regulator uses
\begin{align}
 \varepsilon_n&=\mathcal L_{I_{\max}}(i^d_n)-i^o_n,\nonumber\\
 z^i_n&=\mathcal L_{Z_{\max}}(z^i_{n-1}+g_i\varepsilon_n),\nonumber\\
 u_n&=\mathcal L_{V_{\max}}\!\big(K_i(\varepsilon_n+z^i_n)\big).
 \label{eq:ireg}
\end{align}
The sampled current $i^o_n$ includes an electrical-angle ripple term added to the winding current $i_n$. Here $g_i$ and $K_i$ are the integral increment and proportional gain of the current regulator. For resistance $R$, effective inductance $L$, and back-emf constant $K_e$, the electrical step is
\begin{equation}
 i_{n+1}=a_i i_n+b_i(u_n-K_e\dot\theta_n),\quad
 T^e_n=K_t^{\rm eff} i_{n+1}.
 \label{eq:motor}
\end{equation}
With voltage and speed held over the step, $a_i=\exp(-Rh/L)$ and $b_i=(1-a_i)/R$. The new current generates electromagnetic torque, and the resulting rotor speed enters the next voltage balance. We compare $i^o_n$ with the measured feedback current. The current request $i^d_n$ and the winding state $i_n$ remain separate in the simulation.

\subsection{Deformation, periodic error, and stiffness}
A nominal gear pair defines the output-referred twist $\delta=\theta/N-q$. For an ideal torque transfer $T$, the generalized torques are $(-T/N,T)$ and their mechanical power is $-T\dot\delta$. This simple power balance provides a sign and unit check before adding friction or angle dependence.

We distinguish two mechanisms of periodic excitation. Kinematic error moves the unloaded mesh position. Modulation changes the force generated per unit deflection. Write $\psi=\theta-q$ and let $\ell$ be the magnitude of the lagged load estimate used by the gear model. The effective kinematic error is
\begin{align}
 e(\psi,\ell) &= (a_s+b_s\ell)\sin(2\psi)+(a_c+b_c\ell)\cos(2\psi)\nonumber\\
 &\quad+c_s\sin(4\psi)+c_c\cos(4\psi).
 \label{eq:harmonic}
\end{align}
The constant coefficients $a$ and $c$ have units of radians and $b$ has units of radians per newton meter. The second and fourth orders refer to the relative wave-generator angle. With half-clearance $g$, define $B_g(u)=\mathrm{sgn}(u)\max(|u|-g,0)$. Let $x_f$ describe the incremental deformation of the flexspline in series with the engaged mesh. The deformation and elastic backbone are
\begin{align}
 x &= B_g(\delta-e)-x_f,\nonumber\\
 T^b &= G(|\dot q|)[1+d\sin(2\psi+\phi)]\,P(x).
 \label{eq:backbone}
\end{align}
The continuous function $P$ has three linear segments per loading direction. The model interpolates the gain $G$ at the absolute output speed. The dimensionless depth $d$ and phase $\phi$ describe angular modulation. Within an engaged segment, write $U=G[1+d\sin(2\psi+\phi)]\int_0^xP(v)\,dv$. Holding $G$, $\ell$, and the internal states fixed gives the generalized forces for this elastic term,
\begin{equation}
 (Q_\theta,Q_q)=(-T^b/N-U_\psi,\,T^b+U_\psi),
 \label{eq:power}
\end{equation}
where $U_\psi$ is the partial derivative at fixed $\delta$. It includes both the derivative of modulation and the change in $x$ caused by $e$. The corresponding power is $-T^b\dot\delta-U_\psi\dot\psi$. Thus a change in the mesh geometry modifies both shaft torques before the controller samples the next motion.

\subsection{Memory and dissipation}
An array of bounded springs represents hysteresis. For each element $b$ the torque updates as $z_{b,n}=\clip(z_{b,n-1}+k_b\Delta u_n,-W_b,W_b)$, where $W_b$ is the torque capacity. During contact the hysteresis coordinate is $u=B_g(\delta-e)+e-x_f$. The elements reset when contact opens. Their sum can retain torque while the joint is stationary.

The principal stress-relaxation branch decays at fixed twist. Its exact update for a linear twist increment over one servo interval is
\begin{align}
 a_r&=\exp(-h/\tau_r),\nonumber\\
 T^r_n&=a_r T^r_{n-1}+K_r\tau_r(1-a_r)D_h\delta_n.
 \label{eq:relax}
\end{align}
$K_r$ and $\tau_r$ denote branch stiffness and relaxation time. The installed model also carries two additional relaxation states and two damped modal states driven by the engaged contact deflection. Their generalized forces act on both shafts.

Let $T_c$ be the output-side mesh torque used to scale loss, $\omega=\dot\theta$, $T_0$ an equivalent preload, and $P_s$ and $\omega_s$ positive smoothing scales. In addition to the separate shaft friction laws, the motor opposes motion with the signed torque
\begin{align}
 T^\ell&=\frac{\sqrt{T_c^2+T_0^2}}{N}\left[\mu_s+
 \mu_d\tanh\!\left(\frac{T_c\omega}{N P_s}\right)\right]\nonumber\\
 &\quad\times\tanh(\omega/\omega_s).
 \label{eq:loss}
\end{align}
The first hyperbolic tangent distinguishes driving from backdriving. All six installed pairs satisfy $\mu_s>|\mu_d|$. The resulting contribution to motor power is $-T^\ell\omega\leq0$. This property concerns the loss term alone. The motor also exchanges power with the electrical supply.

\section{Assembly and Identification}
\label{sec:assembly}
\subsection{Assembling the manipulator}
The eRob module implementation \cite{erob} supplies the local drive dynamics. We use Newton \cite{newton} for the spatial dynamics of the assembly. The 34 generalized coordinates $\vct z=[\vct\theta^\top,\vct q^\top,\vct\eta^\top]^\top$ comprise six rotor angles, six output angles, and 22 structural coordinates. Each flange contributes two transverse rotations. Each of the two main tubes contributes two transverse deflections, two bending rotations, and one torsional rotation. The local flexspline and controller states remain internal to the modules.

The CAD model gives the links' masses, centers of mass, and inertia tensors. We rotate each component's centroidal tensor into the link frame and transfer it to the link center of mass. The relative spin of each rotor contributes inertia at its motor coordinate. The assembly includes that spin inertia once. The mounting transformations map positive local rotations to the spatial joint convention. We map forces with the transpose of the velocity transformation to preserve power. The assembled system satisfies
\begin{equation}
 \vct M(\vct z)\ddot{\vct z}+\vct b(\vct z,\dot{\vct z})
 =\vct Q_e+\vct Q_g+\vct Q_f.
 \label{eq:assembly}
\end{equation}
The bias vector contains gravity and velocity-dependent terms. The forces on the right represent motor actuation, gear and friction torques, and link and flange restoring forces, respectively. All six outputs evolve in the same solve. A change in one joint's acceleration can therefore change the reactions seen by the other drives within the mechanical step.

To change the load, let $m_P$, $\vct c_P$, and $\vct I_P$ denote its mass, center of mass, and centroidal inertia in terminal-link coordinates. With $\vct J_v$ evaluated at $\vct c_P$ and angular Jacobian $\vct J_\omega$, the load contributes
\begin{align}
 \Delta\vct M &=m_P\vct J_v^\top\vct J_v+
 \vct J_\omega^\top\vct R_P\vct I_P\vct R_P^\top\vct J_\omega,\nonumber\\
 \Delta\vct b_g &=-m_P\vct J_v^\top\vct g.
 \label{eq:payload}
\end{align}
Here $\vct R_P$ rotates the link frame into the base frame, and $\vct g$ is the gravitational acceleration in that frame. Newton also updates the velocity-dependent bias. Equation~\eqref{eq:payload} makes explicit how a single change at the wrist affects several drives.

We evaluate the structural inertia and bias at every servo tick and take two mechanical substeps of 25~$\mu$s per tick. The solve treats stiff spring and velocity terms implicitly within the active contact segment. It returns the new motor, load, and structural coordinates before the next sensor update. The replay starts at the first recorded command, including the approach to the scored segment. All encoder states thereafter evolve in simulation.

\begin{table}[!t]
\caption{Selected installed actuator parameters}
\label{tab:profile}
\centering\footnotesize\setlength{\tabcolsep}{3.4pt}
\begin{tabular*}{\columnwidth}{@{\extracolsep{\fill}}lrrrrrrr@{}}
\toprule
Axis & $N$ & $K_t^{\rm eff}$ & $A_2$ & $d$ & $K_r$ & $\tau_r$ & $\mu_s$\\
 & & (mN\,m/A) & ($\mu$rad) & & (N\,m/rad) & (ms) & \\
\midrule
J1&121&107.41&111.03&0.0614&8231&3.652&0.1264\\
J2&121&107.53&151.74&0.0539&10813&11.200&0.1582\\
J3&121&95.35&58.09&0.0342&4343&7.669&0.0908\\
J4&101&93.28&67.04&0.1093&362&4.245&0.3370\\
J5&101&103.89&29.78&0.0326&2585&20.723&0.1971\\
J6&101&87.53&31.79&0.1035&1303&19.986&0.3311\\
\bottomrule
\end{tabular*}
\end{table}

\subsection{Separating component and installation parameters}
The test arm has a rated payload of 5~kg and a nominal reach of 912~mm. J1--J3 use eRob110T V4 modules and J4--J6 use eRob70T V4 modules. The respective transverse flange stiffnesses are $1.80\times10^5$ and $8.60\times10^4$~N\,m/rad. The motor models use $(R,L)=(0.097~\Omega,0.191~\mathrm{mH})$ and $(1.33~\Omega,1.739~\mathrm{mH})$, respectively.

For the two module sizes, the register values for position proportional, speed proportional, and speed integral gains are $(750,5600,35)$ and $(600,1200,50)$. The current proportional and integral registers are $(105,20)$ and $(500,60)$. We convert these settings to the gains in \eqref{eq:servo} and \eqref{eq:ireg}. Both encoders use filter setting 5. The motor and output scales have 64 and 32 magnetic periods per revolution, respectively.

Different tests constrain different parameter combinations. Electrical steps at known resistance constrain the winding time constant. Bidirectional motion at matched speeds separates the sign-changing component of friction from a fixed load. Acceleration alone constrains a torque-to-inertia ratio. Varying posture and direction changes the gravity torque and supplies additional information. The fitted $K_t^{\rm eff}$ is an effective current-to-torque scale for the installed drive.

Table~\ref{tab:profile} gives selected parameters of the installed profile (version 4.4.1), where $A_2=(a_s^2+a_c^2)^{1/2}$. All six modules share the same equations. Their geometric errors, relaxation times, friction coefficients, and stiffnesses can differ even within one module size.

\subsection{Estimation stages and separation of records}
The installed parameters were determined in stages. A first pass fitted speed-dependent friction, quadrant-dependent mesh loss, and rotor inertia. Subsequent passes adjusted the directional stiffness, hysteresis, presliding, relaxation, and periodic terms around full-order trajectories. A local perturbation calculation at 3.2~kHz was used to search over parameters. The search windows spanned several velocities, reversals, and load directions. Development records were evaluated in the complete servo and mechanical loops. All results reported below use these complete loops.

The final fit adjusted 18 parameters on J2 and J3. For both joints we varied the positive, negative, and high-load stiffness scales, rotor inertia, effective torque constant, bulk damping, and hysteresis capacity. We also adjusted the two second-order geometry coefficients on J2 and viscous friction and relaxation on J3. We held the remaining axes and mesh-loss coefficients fixed.

We used four 3.8-s windows from one 61.75-s calibration motion and one 3.8-s window from a second motion. Each replay included 0.50~s of preceding commands. For window $w$ and joint $j$, let $\vct e^q_{wj}$ and $\vct e^i_{wj}$ be vectors of position and current residuals in counts and amperes. Our data term was proportional to
\begin{equation}
 \sum_{w,j}\lambda_w\left(
 \left\|\vct e^q_{wj}/10\right\|_2^2+
 \left\|0.8\,\vct e^i_{wj}\right\|_2^2\right).
 \label{eq:fit}
\end{equation}
The first four weights were one and the fifth was 0.65. To accommodate the current polarity conventions in the two recording formats, the fit used the current sign with the smaller sum of squared residuals for each joint and window. During evaluation, the installed coordinate map fixes the current sign for every record.

The bounded Gauss--Newton search used finite differences and scaled each parameter by its allowed range. A penalty of $0.08^2$ on squared normalized departure from the initial parameters regularized the update. At each of five iterations, we tested a full, half, and quarter step and kept the candidate with the smallest data term if it improved on the current value.

We use a multispeed series and a separate spatial maneuver to evaluate the model. Five records cover low and high speeds, a chirp, a varying gravity load, and braking with dwell. A sixth record provides multiscale development data. The three evaluation motions in Table~\ref{tab:paths} were held out from these fitting and selection stages. The robot carried only its terminal flange during these motions. We kept the installed parameters fixed for all evaluations, including the subsequent load change.

\begin{table}[!t]
\caption{Evaluation segments with the terminal flange}
\label{tab:paths}
\centering
\begin{tabular*}{\columnwidth}{@{\extracolsep{\fill}}llrrr@{}}
\toprule
ID & Motion & Time (s) & Peak (rad/s) & Axis samples\\
\midrule
L & Fast Lissajous & 2.90 & 1.783 & 8696\\
S & Extended stop and go & 2.90 & 1.649 & 8696\\
K & Spatial star knot & 2.60 & 0.326 & 7795\\
\bottomrule
\end{tabular*}
\end{table}

\section{Validation Protocol}
\label{sec:protocol}
\subsection{Registering the command clock}
Each drive recorded its internal position reference, output encoder, compensated motor encoder, and current monitor at nominally 500~Hz. One count on the output corresponds to $\rho=2\pi/2^{19}$~rad. The peak speed in Table~\ref{tab:paths} is the largest adjacent command difference across all axes divided by 1.25~ms and converted using $\rho$. The table counts individual axis readings. Their local sampling times need not coincide.

For each controller we regenerate the reference from the issued integer sequence. The recorder index $l$ maps to servo ticks through an offset $\beta$ and a small fractional rate error $\epsilon$,
\begin{equation}
 t_l=\beta+40(1+\epsilon)l.
 \label{eq:time}
\end{equation}
The nominal ratio is $20\,000/500=40$. A coarse search minimizes the mean square difference between the regenerated and recorded references. Within each of ten blocks we then search $\pm240$ ticks about this offset. We measure the width $w$ in ticks of the offsets within 0.25~count$^2$ of the minimum. Blocks with $w\geq100$ or a minimum within five ticks of a search boundary are excluded. We fit the remaining offsets against block times, weighting each residual by $1/\max(3,w)$. When the usable blocks span less than 30\% of the recording, we retain the coarse offset and nominal rate. Neither encoder nor the current enters this fit.

We sample all simulated channels on each axis at the same interpolated times $t_l$ and keep those times fixed across model variants. On L, S, and K the root-mean-square (RMS) discrepancies between reconstructed and recorded internal references were 0.508, 0.064, and 0.130 count, respectively. These values quantify the combined reference reconstruction and time mapping for each maneuver.

\subsection{Output quantities and score}
We divide the compensated motor reading by 256 to remove its eight fractional bits and unwrap it at $2^{17}$ counts per motor revolution. Dividing by $N$ and converting to output counts gives $m$. Let $x$ denote output counts and $i^o$ the sampled current in amperes, with all signs in local coordinates. For a measurement $y$ and prediction $\hat y$, define $\Delta y=y-\hat y$ and let $\mathcal C y$ subtract the mean of the first five samples of that axis and segment. The four residuals are
\begin{align}
 e_q&=\Delta x,\qquad e_m=\mathcal C(\Delta m),\nonumber\\
 e_\delta&=\mathcal C(\Delta m-\Delta x),\qquad
 e_i=\Delta i^o.
 \label{eq:channels}
\end{align}
The motor angle has an arbitrary revolution origin, so $e_m$ and $e_\delta$ assess changes. Absolute output and current offsets remain in their scores. We report the encoder difference in output counts as an indicator of transmission deformation. It incorporates both sensor paths. The transmission model computes torque from the mechanical state, including deformation, contact, and loading history.

For each channel, the root-mean-square error (RMSE) $E=(\sum_{j,l} e_{j,l}^2/n)^{1/2}$ pools $n$ valid axis samples over the indicated records. For a common reference $r$, the difference between measured and predicted tracking errors is $(x-r)-(\hat x-r)=x-\hat x$. This is the prediction error. We also report the robot's tracking error $x-r$ to indicate the magnitude of the response being predicted.

\subsection{Reference-based predictors}
The first predictor passes through the filtered reference. The second applies a constant delay per joint, fitted on the five multispeed records by testing 0 to 10~ms in 50-$\mu$s steps. We also fit two finite impulse response (FIR) predictors. The regressors contain successive differences of the filtered reference at 1.25-ms intervals. For a history length $p$ and a selected set of axes $\mathcal J$,
\begin{equation}
 \hat x_j(t)=r_j(t)+b_j+
 \sum_{a\in\mathcal J}\sum_{\ell=0}^{p-1}
 w_{ja\ell}\nabla r_a(t-25\ell).
 \label{eq:fir}
\end{equation}
Here $r$ is expressed in counts, $t$ in servo ticks, and $\nabla r(t)=r(t)-r(t-25)$. The independent model uses $\mathcal J=\{j\}$. The multivariable model uses all six references. Both predict from present and past commands only.

Following regularized impulse-response estimation \cite{chen}, we center the predictors and response, form the Gram matrix $G_X$, and add $\alpha\,\mathrm{tr}(G_X)/\dim(G_X)$ to its diagonal. The intercept remains unpenalized. For each output and each model, we fit on the five records and select on the sixth over $p=2^k$ for $k=2,\ldots,9$ and $\alpha=10^s$ for $s=-6,\ldots,2$. The selected histories span 80--640~ms. The physical model also uses component data and earlier identification motions. The comparison evaluates the predictors with these respective sources of information.

\subsection{Transmission terms in the closed loop}
For each maneuver in Table~\ref{tab:paths}, we replay its command and approach with five changes to the transmission model, each starting from the full configuration. In four runs we remove one term at a time. We set the second- and fourth-order coefficients in \eqref{eq:harmonic} to zero, set $d=0$ in \eqref{eq:backbone}, set $K_r=0$ in \eqref{eq:relax}, or set $\mu_s=\mu_d=0$ in \eqref{eq:loss}. The fifth run removes periodic kinematic error and primary relaxation together. The remaining parameters, including shaft friction, stay fixed. Each replay recomputes the electrical, mechanical, and controller states throughout the motion.

\begin{figure*}[!t]
\centering
\includegraphics[width=\textwidth]{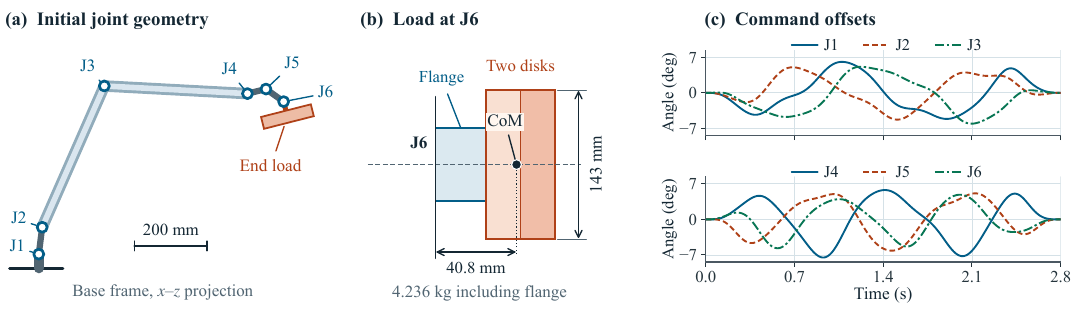}
\caption{Payload experiment. (a) Nominal joint centers at the first reversal command, projected onto the base $x$--$z$ plane. (b) Schematic of the flange and two coaxial disks. The axial distance to the calculated center of mass (CoM) is relative to the bare J6 face. (c) The six commanded angular offsets from the starting configuration are identical in the two load conditions.}
\label{fig:setup}
\end{figure*}

\subsection{Predicting the response to a new payload}
The robot executed the same 2.80-s sequence of six-axis reversals three times with a bare J6 output and three times after mounting a flange and two coaxial steel disks (Fig.~\ref{fig:setup}). The sequence contains 2241 command vectors, including both endpoints. Peak commanded joint speeds ranged from 0.56 to 0.86~rad/s. The Appendix specifies the local commands.

The disks and fasteners weighed 4.000~kg together. The flange contributed 0.236~kg from CAD. Each disk was 143~mm in diameter and 17.3~mm thick. In the model we distributed the fastener mass equally over the two disks. The resulting 4.236-kg assembly had its center of mass 40.8~mm along the J6 axis from the bare face. The axial and two transverse diagonal entries of its centroidal inertia tensor were 0.01055, 0.00592, and 0.00592~kg\,m$^2$, respectively.

Before each loaded run we generated a prediction with the assembly included in \eqref{eq:assembly}. We retained all joint and controller parameters. For a control comparison we replayed the same initial joint positions, drive offsets, and commands offline with the end assembly omitted. We scored both predictions against the same loaded samples at the same times. The bare and loaded trials contributed 25\,201 and 25\,200 axis samples, respectively. The registered reference discrepancies were 0.124 and 0.162 count RMS.

We also asked whether the model predicted the change between the physical configurations. Let $y$ denote either signed current or output position minus the recorded internal reference. Let $\bar y_{P,j}$ and $\bar y_{B,j}$ be the means of three loaded and three bare traces, respectively, for joint $j$. Define
\begin{equation}
 d_j(t)=\bar y_{P,j}(t)-\bar y_{B,j}(t),\qquad
 e_{d,j}(t)=d_j(t)-\hat d_j(t).
 \label{eq:change}
\end{equation}
We form $\hat d_j$ identically from the corresponding predictions. Only this comparison requires interpolating different runs onto a common grid, at 2-ms intervals from 0.002 to 2.798~s.

\section{Results}
\label{sec:results}
\begin{figure*}[!t]
\centering
\includegraphics[width=\textwidth]{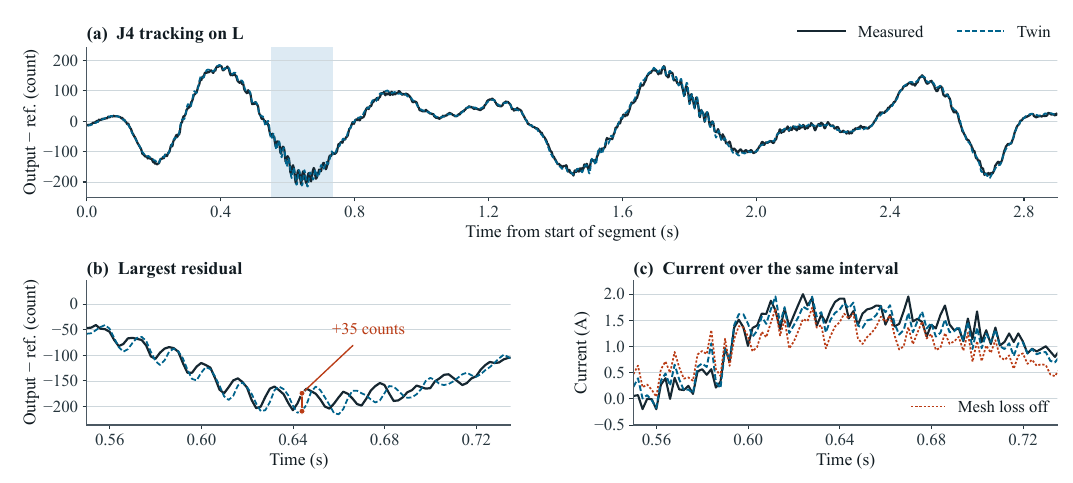}
\caption{Measured and predicted J4 signals on the fast Lissajous maneuver. Subtracting the same regenerated reference exposes the tracking dynamics. The detail shows the largest absolute position residual in the evaluation set. Panel (c) compares feedback current with the complete model and a replay omitting load-dependent mesh loss.}
\label{fig:prediction}
\end{figure*}

\subsection{Predicting tracking error on held-out motions}
Table~\ref{tab:baseline} separates a robot's tracking error from the model's prediction error. On L, treating the reference as the output gives an error of 77.87 counts. A fitted constant delay leaves 57.03 counts. The independent FIR model reduces it to 16.39 counts and the twin to 6.29 counts. The same ordering holds on S. On K the multivariable FIR improves over the independent FIR, whereas the opposite holds on L and S. Increasing the number of linear inputs alone gives no consistent improvement across motions.

\begin{table}[!t]
\caption{Output-position prediction RMSE (counts)}
\label{tab:baseline}
\centering
\begin{tabular*}{\columnwidth}{@{\extracolsep{\fill}}lrrrr@{}}
\toprule
Predictor & L & S & K & Pooled\\
\midrule
Filtered reference &77.87&63.37&17.86&59.82\\
Fitted delay &57.03&48.21&14.98&44.66\\
Independent FIR &16.39&18.08&12.95&16.05\\
Multivariable FIR &17.49&20.76&10.75&17.03\\
Actuator twin &6.29&5.56&3.79&5.36\\
\bottomrule
\end{tabular*}
\end{table}

Across 25\,187 axis samples, the twin reduces position prediction error by 66.6\% relative to the independent FIR predictor. It also has a smaller position error than either FIR model on each of the 18 axis--motion pairs. The pooled median, 95th percentile, and maximum absolute position errors are 3, 11, and 35 counts. The maximum occurs at 0.6439~s on J4 during L (Fig.~\ref{fig:prediction}). The measured deviation was $-174$ counts and the twin predicted $-209$ counts.

\begin{table}[!t]
\caption{Prediction errors at the registered sample times}
\label{tab:signals}
\centering
\begin{tabular*}{\columnwidth}{@{\extracolsep{\fill}}lrrrrr@{}}
\toprule
Record & $E_q$ & $E_m$ & $E_\delta$ & $E_i$ (A) & $E_i/I_{\rm rms}$\\
\midrule
L &6.29&4.98&7.93&0.415&12.9\%\\
S &5.56&4.34&7.56&0.397&12.3\%\\
K &3.79&5.98&4.84&0.323&14.3\%\\
Pooled &5.36&5.11&6.98&0.382&12.9\%\\
\bottomrule
\end{tabular*}
\end{table}

\subsection{Motor motion, transmission deformation, and drive current}
Table~\ref{tab:signals} expresses all three angular residuals in output counts. Trajectory K has the smallest output error and the largest motor error. On J2 of K, the RMS errors for the change in motor position and for output position are 9.95 and 5.04 counts, respectively. The RMS error for the change in encoder difference is 5.35 counts. This last quantity reflects the relative motion of the two shafts, including the extent to which their deviations vary together.

The recorded current is 2.956~A RMS across the three motions. Its prediction RMSE is 0.382~A, or 12.9\% of this value. The 95th percentile and maximum absolute errors are 0.880 and 2.723~A. The denominator includes the current required to support the arm against gravity. The comparison uses the 500-Hz feedback samples.

\begin{figure*}[!t]
\centering
\includegraphics[width=\textwidth]{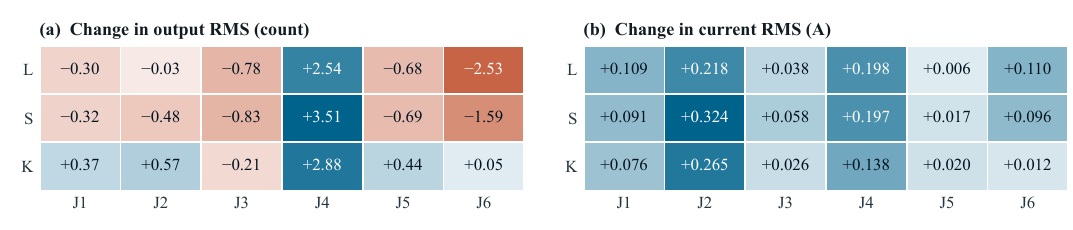}
\caption{Effect of removing only load-dependent mesh loss. Each cell is the RMS error without the loss term minus that with the complete model. Positive values mean that retaining the term improved the prediction. The position result depends on the joint and motion, whereas all 18 current errors increase on removal.}
\label{fig:paired}
\end{figure*}

\subsection{Effects of the transmission terms}
Table~\ref{tab:ablation} compares predictions under identical commands. Removing periodic kinematic error increases $E_q$ by 29.3\%, $E_\delta$ by 35.4\%, and $E_i$ by 7.0\%. The output error increases for 15 of the 18 axis--motion pairs. Removing stiffness modulation increases the pooled output error by 9.7\%. These interventions distinguish the effects of a periodic change in the mesh reference position and a periodic change in stiffness.

\begin{table}[!t]
\caption{Pooled prediction RMSE with selected terms removed}
\label{tab:ablation}
\centering
\begin{tabular*}{\columnwidth}{@{\extracolsep{\fill}}lrrrr@{}}
\toprule
Term removed & $E_q$ & $E_m$ & $E_\delta$ & $E_i$ (A)\\
\midrule
None &5.362&5.113&6.979&0.382\\
Periodic geometry &6.933&6.198&9.451&0.409\\
Stiffness modulation &5.882&5.118&7.556&0.391\\
Primary relaxation &5.877&5.134&7.369&0.396\\
Geometry and relaxation &7.041&6.210&9.624&0.413\\
Mesh loss &5.576&7.084&6.933&0.506\\
\bottomrule
\end{tabular*}
\end{table}

The increase in position RMSE on removing the principal relaxation branch is 0.515 count with periodic geometry active and 0.108 count with it disabled. A change in mesh geometry alters the subsequent deformation history, so the two contributions to prediction error do not add linearly.

Retaining load-dependent mesh loss improves current prediction in all 18 axis--motion pairs (Fig.~\ref{fig:paired}). Removing it raises $E_i$ by 32.3\%, $E_m$ by 38.5\%, and $E_q$ by 4.0\%, while $E_\delta$ falls by 0.7\%. Seven pairs favor the complete model for output position. On L the two position RMSEs are close (6.286 and 6.262 counts), although the pointwise difference between the two predicted positions is 4.414 counts RMS. The corresponding current RMSEs are 0.415 and 0.525~A.

\subsection{Sensitivity to clock registration}
We shifted the times at which we sampled the simulated signals by one servo tick in either direction, keeping all measured samples fixed. Sampling the model one tick later reduces output error to 4.87 counts, but the internal reference discrepancy rises from 0.31 to 2.11 counts (Table~\ref{tab:clock}). Selecting the time shift from the output error would thus give a different clock from the one indicated by the drive reference.

\begin{table}[!t]
\caption{Sensitivity to the time used to sample the model}
\label{tab:clock}
\centering
\begin{tabular*}{\columnwidth}{@{\extracolsep{\fill}}lrrr@{}}
\toprule
Channel or model & $-50\,\mu$s & Registered & $+50\,\mu$s\\
\midrule
Reference (count) &1.941&0.310&2.106\\
Output (count) &6.451&5.362&4.874\\
Output, geometry off &7.806&6.933&6.566\\
Output, loss off &5.828&5.576&6.015\\
Current (A) &0.385&0.382&0.382\\
Current, loss off (A) &0.508&0.506&0.506\\
\bottomrule
\end{tabular*}
\end{table}

Sampling one tick earlier changes the position ranking for mesh loss. At all three sampling times, the model with mesh loss predicts current more accurately, and the model with periodic kinematic error predicts output position more accurately. Sampling the simulation one complete command interval (1.25~ms) late raises the pooled output error to 47.73 counts. The comparisons in Tables~\ref{tab:signals} and~\ref{tab:ablation} use the time mapping determined by the recorded internal reference.

\begin{figure*}[!t]
\centering
\includegraphics[width=\textwidth]{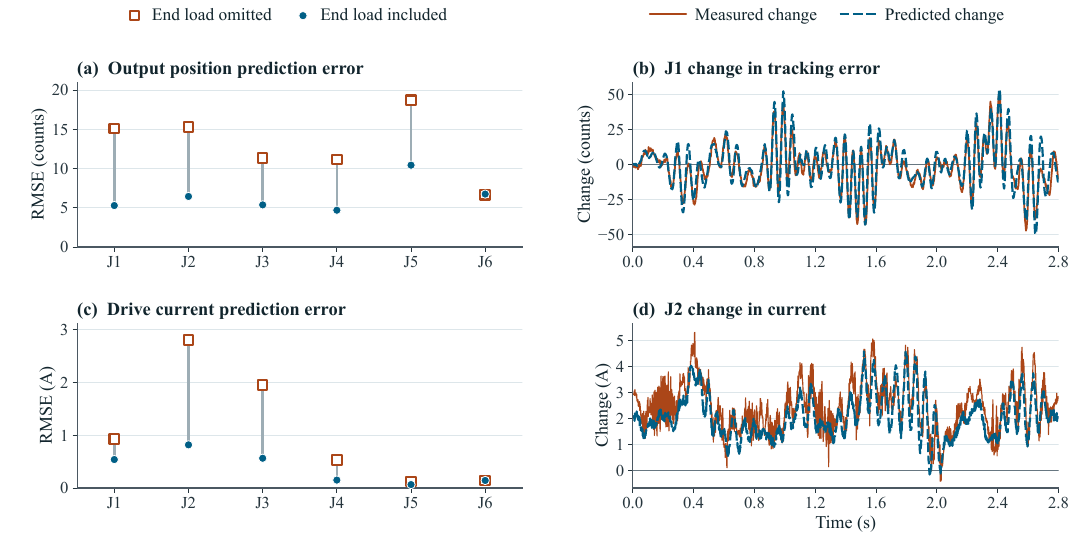}
\caption{Transfer to the 4.236-kg end assembly. (a) and (c) compare two predictions against the same three loaded runs. (b) and (d) show the change from bare to loaded operation, averaged over three runs per condition. The J1 tracking error is output position minus the internal reference.}
\label{fig:transfer}
\end{figure*}

\subsection{Transfer to a different end load}
The twin predicted the bare-wrist runs with position and current RMSEs of 4.57 counts and 0.380~A. With the end assembly included, the corresponding errors on the loaded runs were 6.77 counts and 0.471~A.

Table~\ref{tab:payload} isolates the effect of including the assembly by scoring both models on the same three loaded recordings. Both replays share a measured tracking error of 44.09 counts RMS. Including the load reduces position prediction error by 50.2\% and current prediction error by 67.9\%. The motor displacement RMSE also falls from 7.58 to 6.01 output-equivalent counts.

\begin{table}[!t]
\caption{Measured tracking and prediction errors on the same loaded runs}
\label{tab:payload}
\centering\footnotesize
\begin{tabular*}{\columnwidth}{@{\extracolsep{\fill}}lrrrrr@{}}
\toprule
 & Tracking & \multicolumn{2}{c}{Position RMSE}&\multicolumn{2}{c}{Current RMSE}\\
 & RMS (counts) &\multicolumn{2}{c}{(counts)} &\multicolumn{2}{c}{(A)}\\
\cmidrule(lr){3-4}\cmidrule(lr){5-6}
Run & Measured & Omit & Include & Omit & Include\\
\midrule
1&43.81&13.46&6.55&1.486&0.516\\
2&44.04&13.56&6.80&1.456&0.444\\
3&44.42&13.82&6.96&1.451&0.449\\
\midrule
Pooled&44.09&13.61&6.77&1.464&0.471\\
\bottomrule
\end{tabular*}
\par\smallskip
\parbox{\columnwidth}{\footnotesize Omit and Include refer to the 4.236-kg assembly in the model. The physical assembly was present in every run in this table.}
\end{table}

Both errors fell on J1--J5 in every loaded run (Fig.~\ref{fig:transfer}). To examine the time-varying response, we also removed the mean residual separately for each joint and run. Position RMSE then fell from 13.49 to 6.54 counts and current RMSE from 0.678 to 0.418~A. This comparison removes any benefit from correcting a constant offset on a given axis.

A second check used 56 synchronous six-axis feedback packets per loaded run. Each packet identified the command being applied at its sample time. Scoring at these 168 events directly, without estimating recorder offsets, gave reductions from 13.48 to 6.90 counts and from 1.494 to 0.468~A.

For the change between conditions in \eqref{eq:change}, measured and predicted tracking errors changed by 12.87 and 11.56 counts RMS. Their pointwise discrepancy was 6.10 counts RMS. The corresponding current changes were 1.397 and 1.254~A RMS, with a discrepancy of 0.348~A RMS. Fig.~\ref{fig:transfer}(b) shows the alternating response on J1. On J2, the measured mean current rose by 2.455~A and the predicted mean rose by 2.059~A.

\section{Discussion}
\subsection{How load and transmission forces reach the drive}
Periodic geometry changes the deflection in \eqref{eq:backbone}, whereas mesh loss in \eqref{eq:loss} adds a motor torque that depends on speed and transmitted torque. Both affect shaft motion through \eqref{eq:assembly}. This changes the current request through \eqref{eq:servo} and the back electromotive force through \eqref{eq:motor}. Feedback can counter a torque disturbance by drawing more current even when output position changes little. Within the identified model, geometry had the largest individual effect on position RMSE and mesh loss on current RMSE.

The wrist assembly affects proximal drives through the lever arms in $\vct J_v$ in \eqref{eq:payload}. Including the assembly reduced J1 position RMSE from 15.13 to 5.29 counts and J2 current RMSE from 2.807 to 0.818~A. The changes have different time profiles. For residual $e$ with mean $\bar e$ over one joint and one run,
\begin{equation}
 \overline{e^2}=\bar e^{\,2}+\overline{(e-\bar e)^2}.
 \label{eq:mse}
\end{equation}
Averaging \eqref{eq:mse} across the 18 equally sampled joint--run pairs, the varying term accounted for 99.7\% of the decrease in position mean squared error. For current, 85.2\% of the decrease came from the mean term. The RMS of the 18 mean current residuals fell from 1.298 to 0.215~A. This decomposition describes the time structure of the errors. Both terms can contain gravitational and dynamic effects.

\subsection{Repeatability and scope of the load test}
We tested one arm with and without one added assembly on two different days. To gauge variation across runs, we computed the RMS deviation of each measured trace from its three-run mean on the common grid. Pooled over the axes, the deviations were 2.18 counts and 0.240~A with the bare wrist and 1.61 counts and 0.232~A under load. They describe repeatability within each day. The comparison across days includes any day-to-day variation.

J5 showed the largest discrepancy in the change of tracking error. Its predicted and measured traces correlated at 0.965, but their RMS magnitudes were 9.26 and 16.74 counts. On J6, the predicted change of 0.64 count RMS was small compared with the observed 5.42 counts. J6 position RMSE changed little, from 6.67 to 6.76 counts, when the assembly was included.

\section{Conclusion}
The actuator twins predict joint motion and feedback current from one command sequence. On three held-out motions, the coupled model reduced position prediction error by 66.6\% relative to the independent FIR predictor. Retaining periodic kinematic error improved position prediction in 15 of 18 axis--motion pairs, and retaining mesh loss improved current prediction in all 18. On the three loaded runs, specifying the new assembly at the wrist reduced position and current prediction errors by 50.2\% and 67.9\%, respectively. The same actuator parameters captured the change at the proximal drives across both loads.

\clearpage
\appendix[Reconstructing the Six-Axis Reversal Sequence]
The following construction reproduces the scored command segment in the local shaft coordinates of Fig.~\ref{fig:setup}. At $t=k/800$~s for $k=0,\ldots,2240$, use the frequencies $f_j$ in hertz and phases $\phi_j$ in radians given in Table~\ref{tab:exc}. Define
\begin{align}
 b_j(t)&=\sin(2\pi f_j t+\phi_j)\nonumber\\
 &\quad+0.19\sin(2\pi(1.17+0.63f_j)t-1.5\phi_j)\nonumber\\
 &\quad+0.055\sin(2\pi(2.6+0.31f_j)t+0.3\phi_j).
 \label{eq:excite}
\end{align}
Let $S(u)=10v^3-15v^4+6v^5$, where $v=\clip(u,0,1)$. Multiply $b_j$ by $S(t/0.52)S((2.80-t)/0.52)$. Extend the product by zeros and convolve with a normalized discrete Gaussian of standard deviation 3.5 samples and support $-14,\ldots,14$. Set the first and last filtered values to zero. With $v_{j,k}$ denoting this result, the command is
\begin{equation}
 c_{j,k}=c_{j,0}+\operatorname{round}(A_j v_{j,k}).
 \label{eq:cmd}
\end{equation}
The signed amplitudes in the table include the axis-specific motion scaling. This recipe reproduces all 13\,446 integer values of the six-axis segment. The starting counts use the model's local zeros.

\begin{table}[!h]
\caption{Integer command synthesis for the payload experiment}
\label{tab:exc}
\centering\footnotesize
\begin{tabular*}{\columnwidth}{@{\extracolsep{\fill}}lrrrr@{}}
\toprule
Axis & $c_{j,0}$ (counts) & $A_j$ (counts) & $f_j$ (Hz) & $\phi_j$ (rad)\\
\midrule
J1 & $-117965$ & $-7694.93509$ & 0.67 & 0.18\\
J2 & $-34953$ & $-6553.60000$ & 0.71 & 1.30\\
J3 & $100489$ & $7500.23111$ & 0.64 & 2.40\\
J4 & $-26943$ & $9029.40444$ & 0.91 & $-0.40$\\
J5 & $-141266$ & $8009.95556$ & 0.87 & 2.90\\
J6 & $-150733$ & $6699.23556$ & 1.03 & 1.00\\
\bottomrule
\end{tabular*}
\end{table}

\section*{Data and Code Availability}
The eRob actuator simulator, model library, and six-axis examples are available in \cite{erob}. The Newton documentation is available in \cite{newton}. The Appendix gives the reversal commands. The author retains the installed parameter sets, test recordings, and offline replays for this study.

\section*{Acknowledgment}
The author is employed by ZeroErr Control Co., Ltd., which manufactures the actuators used in the experiments. The company funded this work in full through its internal research and development budget.

The author used OpenAI Codex for literature review, drafting and revising the manuscript, translating text, and scripting the offline analyses and figures. The author takes responsibility for the article.

\urlstyle{same}

\end{document}